\documentclass[letterpaper, 10 pt, conference]{ieeeconf}  
\usepackage{amsmath,amsfonts}
\usepackage{array}
\usepackage[caption=false,font=normalsize,labelfont=sf,textfont=sf]{subfig}
\usepackage{textcomp}
\usepackage{stfloats}
\usepackage{cuted} 
\usepackage{url}
\usepackage{verbatim}
\usepackage{graphicx}
\usepackage{cite}
\usepackage{booktabs}
\usepackage{mathtools}
\usepackage{amsmath}
\usepackage{amsfonts}
\usepackage{amssymb}
\usepackage{makecell}
\usepackage{color}
\usepackage{bm}

\makeatletter
\newcommand{\captionof}[2]{\def\@captype{#1}\caption{#2}}
\makeatother

\IEEEoverridecommandlockouts                              

\title{\LARGE \bf
ParticleNavigation: Sampling-based Active Inference for \\
Range-based Mobile Robot Navigation on a Prior Map
}

\author{Takumi Nakao$^{1}$, Kenji Koide$^{2}$, Mizuho Aoki$^{2}$, Aoki Takanose$^{2}$, Shuji Oishi$^{2}$, Masashi Yokozuka$^{2}$ and Hisashi Date$^{3}$
\thanks{$^{1}$Takumi Nakao is Takumi Nakao is with the Graduate School of Science and Technology, University of Tsukuba, Tsukuba, Ibaraki, Japan, {\tt\small nakao-t@roboken.iit.tsukuba.ac.jp}}%
\thanks{$^{2}$Kenji Koide, Mizuho Aoki, Aoki Takanose, Shuji Oishi and Masashi Yokozukaare are with the National Institute of Advanced Industrial Science and Technology, Tsukuba, Ibaraki, Japan}
\thanks{$^{3}$Hisashi Date is with the Institute of Systems and Information Engineering, University of Tsukuba, Tsukuba, Ibaraki, Japan}
}

\begin{document}

\maketitle
\thispagestyle{empty}
\pagestyle{empty}

\begin{abstract}
This work presents a novel navigation framework that integrates active inference with large-scale sampling-based probabilistic inference for range-based robot navigation on a prior map. To the best of our knowledge, this is the first navigation framework to perform planning and control directly over a complex, multimodal posterior distribution of the robot pose represented by a large number of particles, rather than relying on a single pose estimate as in conventional navigation stacks. By accounting for the full pose uncertainty, the proposed framework enables robust navigation by simultaneously pursuing the navigation goal and information gathering actions that reduce pose uncertainty. Experimental results demonstrated the robustness of the proposed framework even in highly ambiguous conditions in real-world experiments, where no initial pose is given. 
\end{abstract}

\section{INTRODUCTION}
Autonomous mobile robots are increasingly deployed in real-world applications, including autonomous driving and last-mile delivery. However, reliable operation in diverse situations requires decision makeing under uncertainty~\cite{probrobo}. Conventional navigation stacks separately estimate the robot pose and perform planning and control based on that estimate. They often fail to reach a goal when the pose estimate is largely uncertain and contain errors from the true pose.

A partially observable Markov decision process (POMDP)~\cite{lauri2022partially} provides a mathematical framework for decision-making under state uncertainty. A POMDP policy maps belief states to actions so as to maximize the expected cumulative discounted reward. Although various POMDP solvers have been developed with theoretical foundations, applying them to robotic systems remains challenging because planning over continuous and complex state, observation, and action spaces is computationally expensive. $\rho$POMDP~\cite{araya2010pomdp} is an extension of POMDPs in which the reward depends on the belief, also known as belief-space planning~\cite{Platt-RSS-10}. By incorporating belief-dependent reward such as entropy or information gain, these approaches can induce exploration behaviors to reduce state uncertainty while pursuing a task objective.

Active inference (AIF)~\cite{10.7551/mitpress/12441.001.0001} provides an alternative framework for decision-making under partial observability, in which state estimation and control are formulated as probabilistic inference under a generative model~\cite{lanillos2021active}. This framework is grounded in the free energy principle, according to which living systems act and perceive so as to minimize surprise, which measures the discrepancy between predicted and actual observations. Since directly minimizing surprise is generally difficult, active inference is formulated in terms of two free-energy quantities: variational free energy (VFE) and expected free energy (EFE). The minimization of VFE and EFE corresponds to state estimation, planning and control, respectively. Active inference has also been applied to robot navigation~\cite{10.1007/s00422-018-0753-2, lanillos2021active}, and several studies have demonstrated active-inference-based robotic systems in real-world environments~\cite{CATAL2021192}.
\begin{figure}
   \centering
   \vspace{0.5em}
   \includegraphics[width=1.0\linewidth]{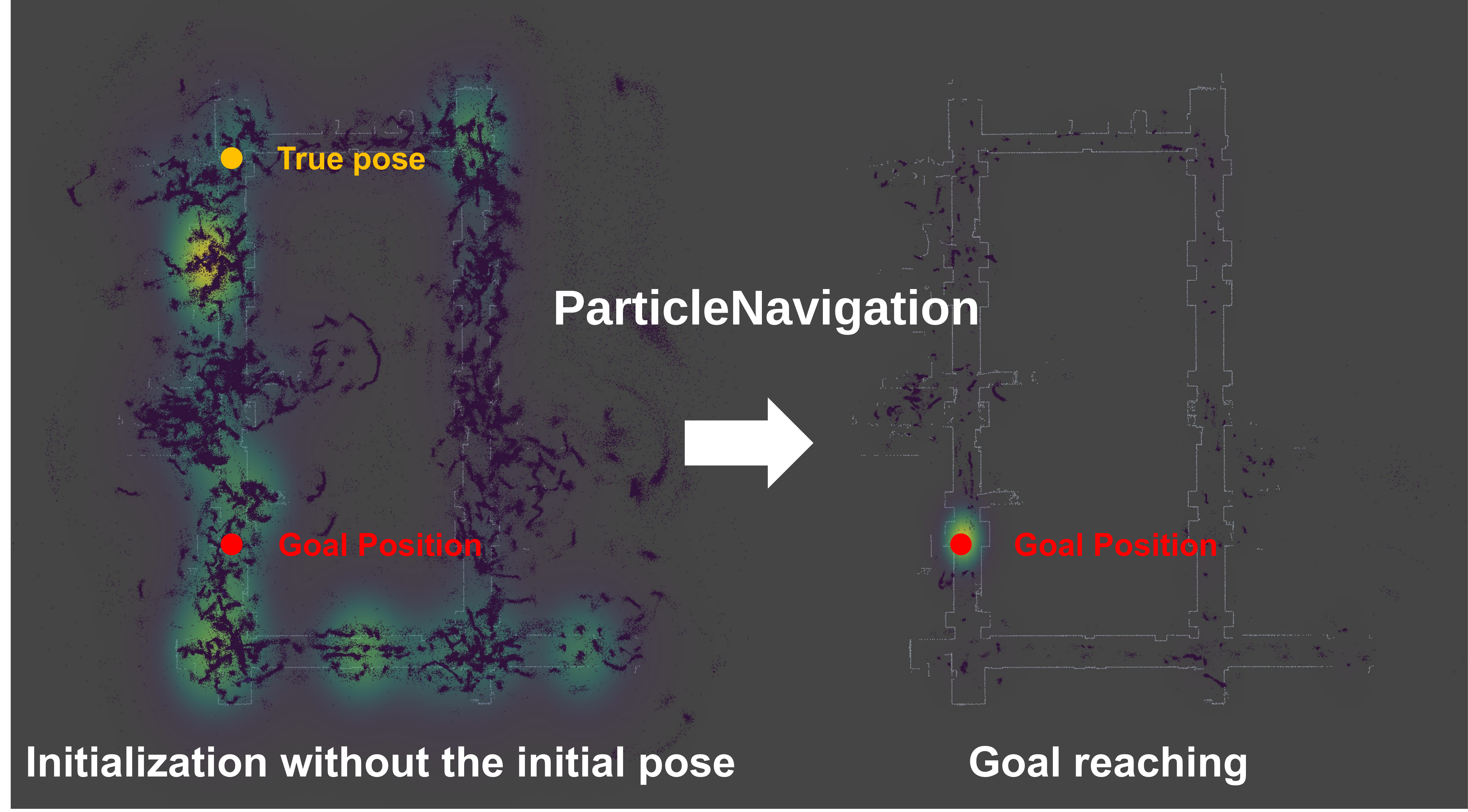}
   \caption{Navigation without a known initial pose in the proposed framework. The left figure shows the posterior distribution of the robot pose estimated using one million particles and the kernel density estimation on the point cloud map. The right figure shows the posterior distribution after the robot reaches the goal. The red point shows the goal position. The proposed framework selects actions that simultaneously drive the robot toward the goal and reduce state uncertainty in the belief space, thereby enabling robust navigation even under the extreme state uncertainty.}
\label{fig:thumbnail}
\end{figure}

In both frameworks, however, existing methods often rely on restrictive assumptions, such as Gaussian assumptions, or are limited to obtaining approximate solutions through discrete representations~\cite{Platt-RSS-10, indelman2015planning, 10.1007/s00422-018-0753-2, zheng2022belief}. Consequently, these methods have yet to achieve widespread applicability in practical robot navigation systems because they cannot represent the largely multimodal state uncertainty and perform long-term planning.

In this work, we present a novel navigation framework that integrates active inference with large-scale sampling-based probabilistic inference for range-based robot navigation on a prior map. For localization, we estimate the posterior distribution of the sensor state using a large number of particles through an extension of MegaParticles~\cite{Koide_2024mega}, a Monte Carlo localization method that achieves high sampling efficiency using GPU-accelerated Stein particle filter. For planning and control, we build a local robot-centric EFE grid map from the nonparametric posterior distribution, and then find the optimal policy using model predictive path integral (MPPI)~\cite{williams2018information}. The proposed framework enables action selection based on nonlinear and non-Gaussian belief distributions, allowing the robot to account for substantial state uncertainty. Furthermore, the entire framework is designed to exploit GPU parallelism, enabling efficient processing of a large number of samples (e.g., one million particles).

To demonstrate the robustness of the proposed framework under extreme state and observation uncertainty, we conducted a real-world experiment in which the initial state was unknown. The experimental results showed that the proposed framework achieved robust navigation by directly incorporating the estimated complex posterior distribution into planning and control.

\section{Related Work}
In this section, we review prior work on robot navigation under state uncertainty. We organize the literature along two aspects that are particularly relevant to our problem: the representation of the state distribution (unimodal or multimodal), and the problem formulation (maintaining localization without failure, switching between exploration and exploitation modes, or performing exploration and exploitation simultaneously). In robot navigation, exploration refers to epistemic actions that acquire information to reduce state uncertainty, whereas exploitation refers to actions that make progress toward the goal.

\subsection{Belief Space Planning}
Most of the existing of belief space planning methods represent the belief using a unimodal Gaussian distribution. The Belief Roadmap (BRM)~\cite{prentice2009belief} predicts the evolution of state uncertainty along candidate paths and selects trajectories that maintain sufficiently reliable localization. SLAP~\cite{agha2018slap} can recover from large localization errors, including kidnapping events, while continuing to make progress toward the goal. These approaches are effective when the belief does not exhibit strong multimodality. However, explicitly representing severe state ambiguity remains difficult when an unknown initial pose or perceptual aliasing gives rise to multiple plausible state hypotheses.

To account for nonlinear and multimodal uncertainty, Vahs et al. proposed a safety-aware controller based on Conditional-Value-at-Risk and particle filter, demonstrating risk-aware planning that avoids unsafe regions~\cite{vahs2024risk}. Multimodal belief representations are also employed for global localization and recovery from localization failures. M3P~\cite{agarwal2015motion} represents the belief using a Gaussian mixture model and selects informative actions to reduce state uncertainty. Once the uncertainty is sufficiently resolved, the robot transitions to goal-directed navigation. M3P was evaluated only in a limited simulation and not in real-world experiments. Also, maintaining a nonparametric belief over continuous robot poses while simultaneously accounting for both information acquisition and goal-directed progress remains challenging.

\subsection{Active Inference}
Active inference (AIF) provides a framework for incorporating exploration and exploitation within a unified decision-making objective. In particular, EFE includes both epistemic value, which favors information gathering actions, and pragmatic value, which favors outcomes consistent with task preferences. Although several works applied AIF to robot navigation using discrete representations~\cite{10.1007/s00422-018-0753-2} or deep learning~\cite{CATAL2021192}, they have not yet apply to practical robot navigation under multimodal state uncertainty remains challenging. In particular, previous approaches have not addressed planning and control directly over a nonparametric pose distribution represented by a large number of particles.

To the best of our knowledge, the proposed framework is the first navigation framework that addresses this problem by performing planning and control directly over the multimodal posterior distribution represented by a large number of particles. Rather than first resolving state ambiguity and then switching to goal-directed navigation as in the conventional methods, the framework selects actions based on EFE. This enables the robot to navigate toward the goal even under severe multimodal state uncertainty while simultaneously resolving that uncertainty.
\begin{figure}[t]
   \centering
   \vspace{0.5em}
   \includegraphics[width=1.0\linewidth]{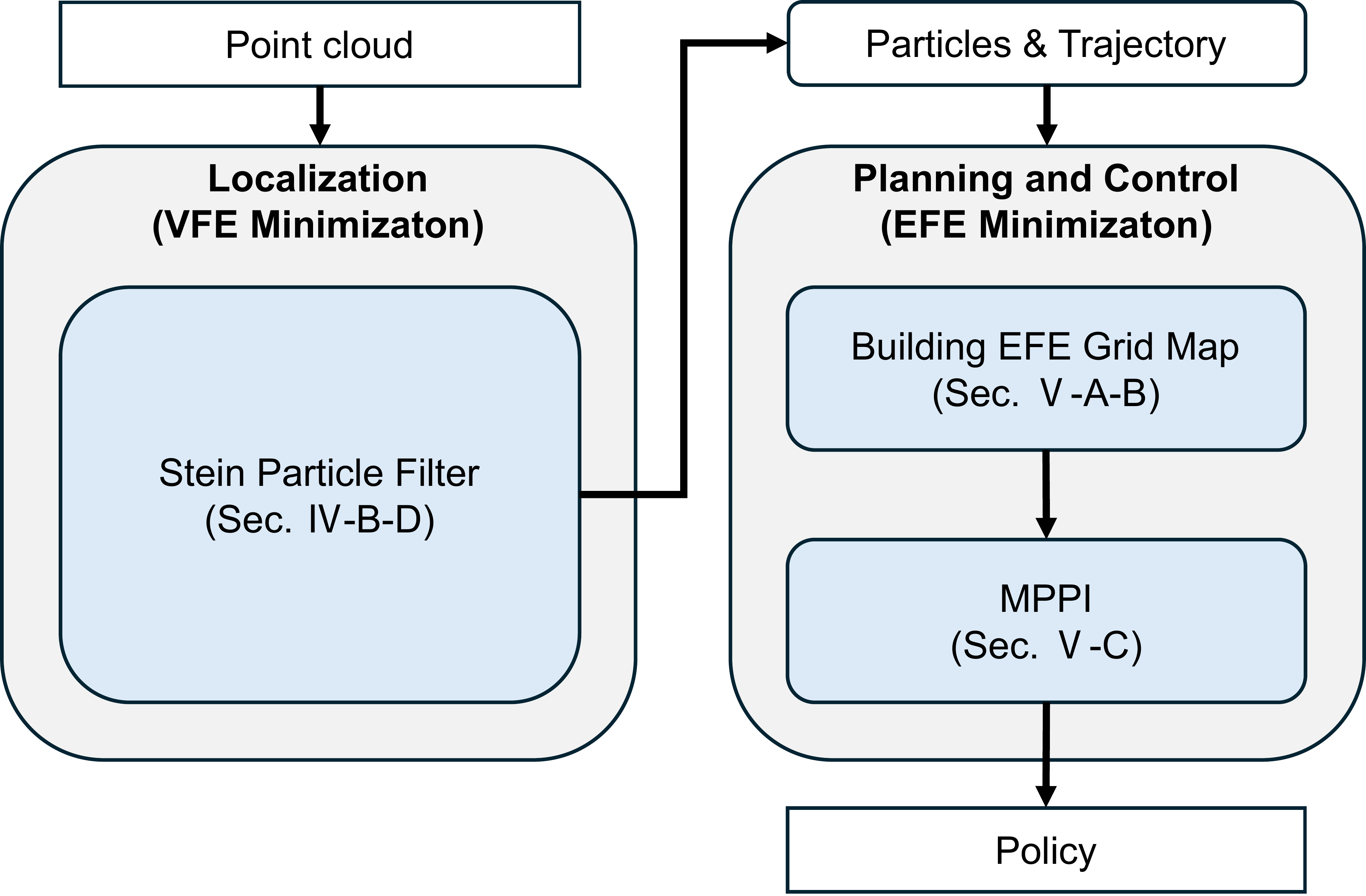}
   \caption{Framework overview. The proposed framework comprises localization, and planning and control modules. Upon receiving a point cloud, the localization module approximates the posterior distribution of the robot pose with a finite number of particles using an extension of Stein particle filter. Based on the estimated trajectories of particles, it then computes the information gain in the planning and control module. The planning and control module receives the state posterior distribution and the trajectory estimates, builds the robot-centric EFE grid map, and obtains the policy to maximize EFE using MPPI.}
\label{fig:overview}
\end{figure}

\section{Framework Overview}
The objective of this framework is to navigate a robot equipped with a 2D range sensor to target location. We assume that no initial information on the robot position is given, thus the robot needs to deal with the extreme uncertainty of the robot state. To this end, we combine active inference (AIF) and massive sampling-based probabilistic inference. Fig.~\ref{fig:overview} shows the proposed framework overview. Applying AIF to the robot navigation problem, localization can be interpreted as VFE minimization, and planning and control can be interpreted as EFE minimization. The proposed framework is designed to be well suited for GPU parallelism, enabling efficient optimization of VFE and EFE using a large number of samples.


\subsection{Notation}
We define the state to be estimated as the robot pose, ${\bm x} := {\bm T} \in {\rm SE}(2)$, and denote the corresponding robot position by ${\bm y} \in \mathbb{R}^2$, the observation as the 2D point cloud, ${\bm z} := {\mathcal P} = \{{\bm p}_k \in \mathbb{R}^2\}_{k=1}^K$, and the policy (i.e., control input sequence) as $\pi := [{\bm u}_0, {\bm u}_1, \ldots, {\bm u}_T]$ and ${\bm u}_t \in \mathbb{R}^2$ (i.e., linear and angular velocities). $\mathcal{P}_M = \{{\bm p}_l \in \mathbb{R}^2\}_{l=1}^L$ denotes the prior point cloud map. We use $\tilde{\bm x}$ and $\tilde{\bm z}$ to denote the future state and observation, respectively. The goal position is denoted by ${\bm y}_g \in \mathbb{R}^2$.

\subsection{Variational Free Energy Minimization}
VFE minimization can be interpreted as localization in robot navigation. In active inference, VFE is minimized as a tractable surrogate for surprise, which is generally intractable to compute directly. In machine learning, VFE is also known as the negative evidence lower bound (ELBO)~\cite{prml} and can be expressed as
\begin{gather}
   \mathcal{F}(q, {\bm z}) = \underbrace{D_{KL}[q({{\bm x}}) \| p({\bm x}|{\bm z})]}_{\text{Divergence}} - \underbrace{\ln p({\bm z})}_{\text{Surprise}},
\end{gather}
where $q({\bm x})$ denotes an approximate posterior distribution of the state. For a given observation ${\bm z}$, the surprise term is independent of $q({\bm x})$. Therefore, minimizing VFE with respect to $q({\bm x})$ is equivalent to minimizing the divergence between the approximate posterior $q({\bm x})$ and the true posterior $p({\bm x}\mid{\bm z})$. In the context of robot navigation, this optimization corresponds to inferring the robot state and can thus be interpreted as localization. However, conventional methods often rely on parametric posterior approximations, such as Gaussian or Laplace approximations, which lead to planning and control under an unreliable approximate posterior distribution in nonlinear and non-Gaussian settings~\cite{lanillos2021active}.

To faithfully approximate the posterior distribution, we represent it using the following weighted empirical distribution:
\begin{align}
   q({\bm x}) = \sum_{i=1}^N \omega^i \delta({\bm x} - {\bm x}^i),
\end{align}
where $N$ denotes the number of particles, and ${\bm x}^i$ and $\omega^i$ denote the state and weight of the $i$-th particle, respectively. We efficiently approximate this distribution using the extension of Stein particle filter~\cite{Maken_2022}.

\subsection{Expected Free Energy Minimization}
EFE minimization can be interpreted as planning and control in robot navigation. To find the optimal policy by predicting future observations based on the current belief, EFE balances the exploitation–exploration trade-off over future trajectories as follows:
\begin{align}
   \label{eq:efe}
   \mathcal{G}(\pi) \approx & \underbrace{D_{KL}[q(\tilde{{\bm x}} | \pi) \| p(\tilde{{\bm x}} | {\bm y}_g)]}_{\text{Cost}:~{\mathcal G}_{\text{cost}(\pi)}} \notag\\
                           -& \underbrace{\mathbb{E}_{q(\tilde{{\bm x}}, \tilde{{\bm z}} | \pi)} [D_{KL}[q(\tilde{{\bm x}} |\tilde{{\bm z}}, \pi) \| q(\tilde{{\bm x}} | \pi)]]}_{\text{Information gain}:~{\mathcal I}(\pi)}.
\end{align}
where the goal position ${\bm y}_g$ is also known as preference in active inference. Minimizing the first term favors policies whose predicted state trajectories are consistent with the goal-directed preference, corresponding to exploitation. The negative information-gain term, on the other hand, promotes policies that acquire informative observations and reduce state uncertainty, corresponding to exploration. 

We employ MPPI~\cite{williams2018information} to optimize EFE over the policy. However, direct EFE evaluation for many candidate policies is computationally expensive because the approximate posterior is represented by a large number of particles. We therefore build the EFE grid map from the approximate posterior distribution, allowing efficient evaluation of numerous candidate policies.

\section{Localization (VFE Minimization)}
\label{sec:localization}
To faithfully represent the nonlinear and multimodal posterior distribution of the robot state, we employ a large number of particles (e.g., one million particles) and process them by leveraging GPU parallelism. We extend Stein particle filter~\cite{Maken_2022} by applying Stein variational Newton (SVN)~\cite{detommaso2018stein} using an approximation based on the LSH-based iterative neighbor particle search~\cite{Koide_2024mega}. 

\subsection{Observation Likelihood}
We utilize the Generalized ICP (GICP) registration error function to measure the likelihood of 2D range scan observations~\cite{segal2009generalized}. In GICP, each point is modeled as a Gaussian ${\bm p}_k \sim \mathcal{N}({\bm \mu}_k, {\bm \Sigma}_k)$ representing the local surface shape computed from neighbor points. The GICP error function is defined as:
\begin{gather}
\label{eq:error}
    e({\bm T}) = \sum_{(k,l)\in{\mathcal C}} e_{kl}, \\
    e_{kl} = {\bm d}_{kl}^{\top} ({\bm \Sigma}_l + {\bm T} {\bm \Sigma}_k {\bm T}^{\top})^{-1} {\bm d}_{kl},
\end{gather}
where ${\bm d}_{kl}={\bm \mu}_l - {\bm T} {\bm \mu}_k$ denotes the residual between scan point ${\bm \mu}_k$ and map point ${\bm \mu}_l$. We define ${\bm \Omega}_{kl} = ({\bm \Sigma}_l + {\bm T} {\bm \Sigma}_k {\bm T}^{\top})^{-1}$ and keep it fixed at the linearization point. $\mathcal{C}$ denotes the set of corresponding point pairs in the scan and map point clouds.
Because the error function in Eq.~\ref{eq:error} has a weighted least-squares form, we derive analytical Jacobian matrices, information vector, and the information matrix are given by:
\begin{align}
   {\bm J}_{kl} &= \frac{\partial {\bm d}_{kl}}{\partial {\bm T}} = \big[ -({\bm T}{\bm p}_k)_{\times}, \mathbb{I}_{3\times3} \big], \\
   \label{eq:gicp_b}
   {\bm b} &= \sum_{(k,l)\in \mathcal{C}} {\bm J}_{kl}^\top {\bm \Omega}_{kl} {\bm d}_{kl}, \\
   {\bm H} &= \sum_{(k,l)\in \mathcal{C}} {\bm J}_{kl}^\top {\bm \Omega}_{kl} {\bm J}_{kl},
   \label{eq:gicp_H}
\end{align}
where $()_\times$ transforms a vector into a skew-symmetric matrix.

To accelerate correspondence search for GICP with the prior map point cloud, we precompute a grid map that contains the index of the nearest neighbor map point in each grid cell. This grid map enables efficient correspondence search on a GPU by simply looking up corresponding cells.

\subsection{Prediction Step}
To update each particle pose using the odometry estimate $\Delta{\bm T}$ and the sampled noise ${\bm \delta}^i\sim\mathcal{N}(0, {\bm \Sigma})$, we perform GICP~\cite{segal2009generalized} between the previous and current observations. ${\bm \Sigma}$ denotes the covariance of the GICP estimate. Each particle pose is updated as ${\bm T}^i = {\bm T}^i \Delta{\bm T} \exp({\bm \delta}^i)$. When the point clouds are degenerate and ${\bm \Sigma}$ becomes rank-deficient, we add a diagonal damping term to ${\bm \Sigma}$ to ensure numerical stability.

\subsection{Correction Step}
To correct the approximate posterior distribution $q({\bm x})$, we employ SVN with GICP registration error as the likelihood function. In SVN, the update vector ${\bm \xi}^i$ of each particle is obtained by solving the normal equation ${\tilde{\bm H}}^i {\bm \xi}^i = -\tilde{\bm b}^i$, where the Hessian matrix ${\tilde{\bm H}}^i$ and the gradient vector $\tilde{\bm b}^i$ are computed as follows:
\begin{align}
\label{eq:b}
   {\tilde {\bm b}^i} &= \frac{\sum_{j \in \mathcal{N}^i} \bigl( k({\bm T}^j, {\bm T}^i) {\bm b}^i + {\bm \nabla}_{{\bm T}^j} k({\bm T}^j, {\bm T}^i) \bigr)} {{\sum_{j \in \mathcal{N}^i} k({\bm T}^j, {\bm T}^i)}}, \\
   {\tilde {\bm H}^i} &= \frac{\sum_{j \in \mathcal{N}^i} \bigl( k({\bm T}^j, {\bm T}^i)^2 {\bm H}^j + ({\bm \nabla}_{{\bm T}^j} k({\bm T}^j, {\bm T}^i))^{\otimes 2} \bigr)} {{\sum_{j \in \mathcal{N}^i} k({\bm T}^j, {\bm T}^i)}},
\label{eq:H}
\end{align}
where the gradient vector ${\bm b}^i$ and Hessian matrix ${\bm H}^i$ of each particle are computed by GICP between the current and prior map point clouds as shown in Eqs.~\ref{eq:gicp_b} and \ref{eq:gicp_H}. $k({\bm T}^j, {\bm T}^i)$ denotes the exponential kernel function, and $\mathcal{N}^i$ denotes the set of indices of neighbor particles obtained using LSH-based iterative neighbor particle search~\cite{Koide_2024mega}. In the original SVN formulation, the terms in Eqs.~\ref{eq:b} and~\ref{eq:H} are normalized by $1/N$, whereas we instead normalize them by the sum of the kernel values, $1/\sum_{j\in \mathcal{N}^i}k({\bm T}^j, {\bm T}^i)$. Normalization by \(1/N\) can result in excessively small particle updates when a large number of particles is used, leading to slow convergence.

\subsection{Weighting Step}
After updating each particle pose, we compute the particle weight by spatially smoothing the particle weights across neighbor particles as follows:
\begin{align}
   \omega^i = \frac{\sum_{j \in \mathcal{N}^i} k({\bm T}^j, {\bm T}^i) \tilde{l}^j}{\sum_{j \in \mathcal{N}^i} k({\bm T}^j, {\bm T}^i)} \tilde{\omega}^i,
\end{align}
where $\tilde{l}^i$ and $\tilde{\omega}^i$ denote the normalized likelihood and weight, respectively.


\section{Planning and Control (EFE Minimization)}
\label{sec:pandc}
\begin{figure}[t]
   \centering
   \vspace{0.5em}
   \includegraphics[width=1.0\linewidth]{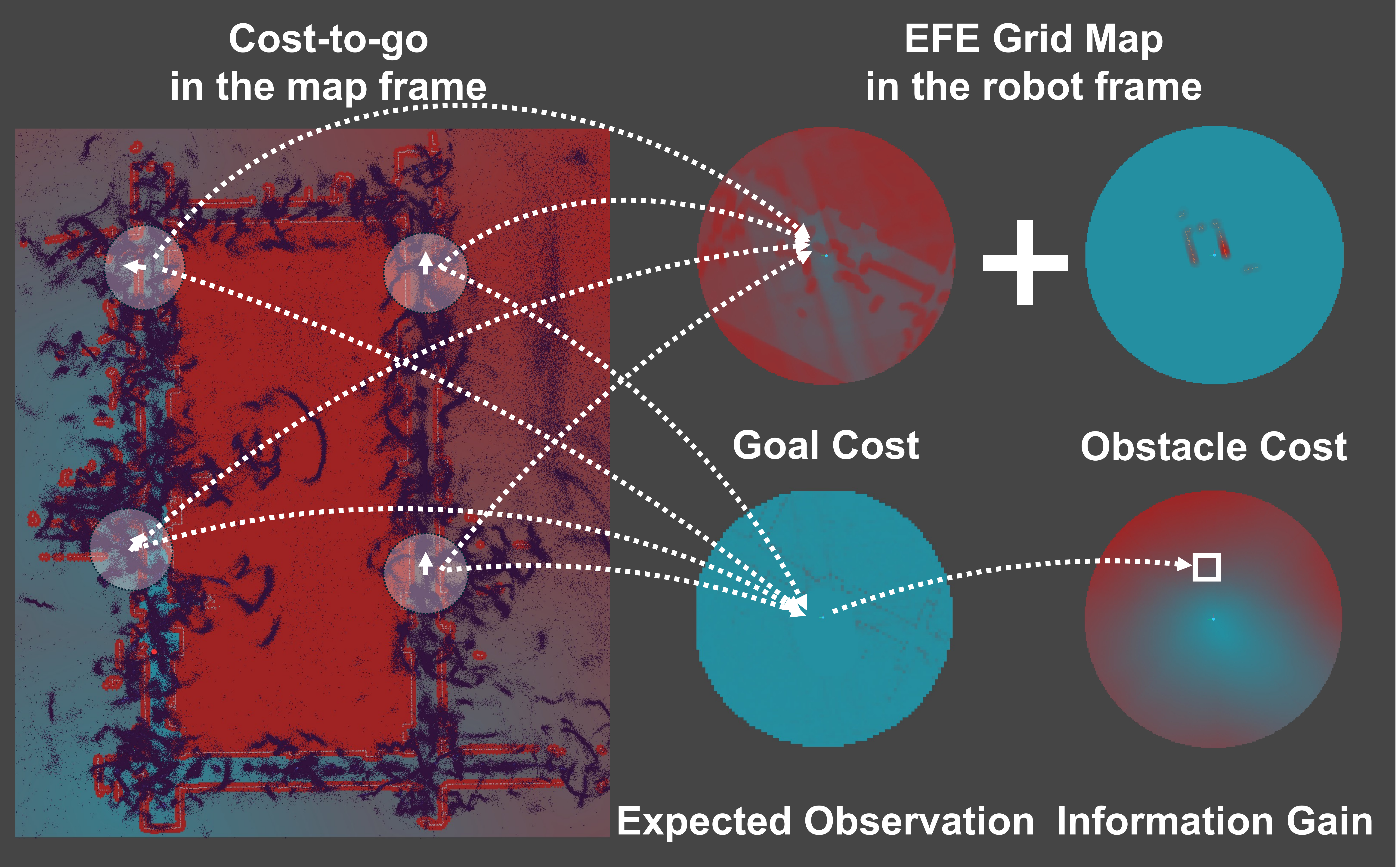}
   \caption{The EFE grid map. Cell values are color-coded from blue (low) to red (high). The leftmost map shows the cost-to-go map precomputed using Dijkstra's algorithm, with particle poses overlaid in the map frame. The EFE grid map comprises the goal cost, obstacle cost, and information gain maps. The goal cost map is obtained by transforming the cost-to-go map into the robot frame for each particle and calculating the weighted summation of the costs using the particle weights. The information map is computed from the expected observations computed by transforming the point cloud map into the robot frame for each particle and calculating the weighted summation of the resulting occupancy probabilities using the particle weights.}
\label{fig:efe}
\end{figure}

To find the optimal policy, we employ MPPI~\cite{williams2018information} with the EFE grid map, which is the 2D grid map including each term of EFE in Eq.~\ref{eq:efe}. Fig.~\ref{fig:efe} is an overview of the EFE grid map, which allows us to evaluate a large number of rollouts effectively by only looking up cells in the EFE grid map.

\subsection{Cost of EFE}
We introduce the cost of EFE for reaching the goal as follows:
\begin{align}
   {\mathcal G}_{cost}(\pi) &= \omega_t {\mathcal G}_t(\tilde{\bm x}_T) + \sum_{t=0}^{T-1} {\mathcal G}_r(\tilde{\bm x}_t, {\bm u}_t),
\end{align}
where $\tilde{\bm x}_t^i$ denotes the pose of the particle $i$ relative to its current pose ${\bm x}^i$. In addtion, $\omega_t$ is the weight of the terminal cost. The terms ${\mathcal G}_t$ and ${\mathcal G}_r$ denote the terminal and running costs, respectively, and are defined as: 
\begin{align}
   {\mathcal G}_t(\tilde{\bm x}_T) &= \omega_g {\mathcal G}_g(\tilde{\bm x}_T), \\
   {\mathcal G}_r(\tilde{\bm x}_t, {\bm u}_t) &= \omega_g {\mathcal G}_g(\tilde{\bm x}_t) + \omega_o {\mathcal G}_o(\tilde{\bm x}_t) + \omega_c {\mathcal G}_c({\bm u}_t),
\end{align}
where the terms $\mathcal{G}_g$, $\mathcal{G}_o$, and $\mathcal{G}_c$ respectively denote the goal, obstacle and control costs, and $\omega_g$, $\omega_o$, and $\omega_c$ are their weights. Each cost is defined as:
\begin{align}
   {\mathcal G}_g(\tilde{\bm x}_t) &= \sum_{i=1}^N \omega^i {\mathcal G}_{d}(\tilde{\bm x}_t^i), \\
   {\mathcal G}_o(\tilde{\bm x}_t) &= \begin{cases}
      0 & \text{if no collision} \\
      1 & \text{if collision}
   \end{cases}, \\
   {\mathcal G}_c(\tilde{\bm x}_t) &= \|{\bm u}_t\|_2.
\end{align}

The cost-to-go map $\mathcal{G}_d$, where each cell stores the distance to the goal, is precomputed during initialization using Dijkstra's algorithm~\cite{latombe1991robot}, and each obstacle cell is assigned the maximum cost value in the map. A naive evaluation of the goal cost requires querying the cost-to-go map for the rollout states of every policy, even though many rollout trajectories are similar to one another. This results in substantial redundant computation when a large number of rollouts are evaluated. To reduce this redundancy, we build the weighted summation of the cost-to-go map and evaluate the goal cost of each rollout by querying this map. Similarly, the obstacle cost is evaluated by querying a precomputed obstacle cost map.

\subsection{Information Gain of EFE}
\label{sec:ig}
We quantify the information gain of a candidate trajectory based on binary entropy. The information gain measures how much the uncertainty in the state can be reduced by future observations along a candidate trajectory. Ideally, these observations would be simulated by casting sensor rays along the trajectory.

However, such simulation incurs a high computational cost. To obtain a computationally efficient approximation, we define the predicted measurement region $P_f({\bm p}_k)$ as the region swept by a disk of radius $r$ along the straight-line trajectory from the initial position ${\bm y}^i$ to the terminal position ${\bm y}^i_T$. We define the predicted observation as follows:
\begin{gather}
   \tilde{\bm z}^i(\pi) = \tilde{\bm z}^i(\tilde{\bm y}_T) = \{ {\bm p}_k \in \mathcal{P}_m \mid P_{f}({\bm p}_k) \land \neg P_{p}({\bm p}_k) \}, \\
   P_{f}({\bm p}_k) = \min_{\lambda\in[0,1]} \| {\bm p}_k - ((1-\lambda){\bm y}^i + \lambda \tilde{\bm y}^i_{T}) \|_2 \le r, \\
   P_{p}({\bm p}_k) = \min_{\substack{j \in \{-n,\ldots,-1\} \\ \lambda\in[0,1]}} \| {\bm p}_k - ((1-\lambda){\bm y}_j^i + \lambda {\bm y}^i_{j+1}) \|_2 \le r,
\end{gather}
where $P_f({\bm p}_k)$ tests whether the point lies in the predicted measurement region, whereas $P_p({\bm p}_k)$ tests whether it lies in a previously traversed measurement region. The predicted observation $\tilde{\bm z}^i(\pi)$ does not include the past observation for the information gain. Using the predicted observations, we compute the information gain as:
\begin{align}
   {\mathcal I}(\pi) &= \sum_l \bigl( -p_l \log_2 p_l - (1 - p_l) \log_2 (1-p_l) \bigr), \\
   p_l &= \sum_i \omega^i p_l(\tilde{\bm z}^i(\tilde{\bm y}_T)),
\end{align}
where $p_l(\tilde{\bm z}^i(\tilde{\bm y}_T))$ is the binary occupancy value in the $l$-th cell of the occupancy grid map.

In general, the information gain is defined as $I({\bm x};{\bm z})=H({\bm z})-H({\bm z} \mid {\bm x})$. In our formulation, however, we omit the $H({\bm z} \mid {\bm x})$ term because it penalizes plans that traverse degenerate regions. Owing to the short planning horizon, the proposed method cannot capture the potential long-term benefits of traversing such regions. In our setting, substantial state uncertainty arises primarily in locally ambiguous environments, such as corridors, and the robot pose typically becomes distinguishable again after leaving these regions. For computational efficiency, as the weighted summation of the cost-to-go map, we build the information gain map before evaluating each rollout.

\subsection{MPPI}
To obtain the optimal policy for ${\mathcal G}(\pi) \approx {\mathcal G}_{cost}(\pi) - {\mathcal I}(\pi)$, we employ MPPI~\cite{williams2018information}, which is a sampling-based stochastic optimal control algorithm. In MPPI, we first sample $M$ rollout policies $\pi^m$ from a Gaussian distribution and evaluate the EFE of each rollout. The optimal policy is then computed as the weighted average of the sampled rollout policies:
\begin{align}
   \pi^* = \sum_{m=1}^M \frac{\exp(-\frac{1}{\lambda} \tilde{\mathcal G}(\pi^m))\pi^m}{\sum_{n=1}^M \exp(-\frac{1}{\lambda} \tilde{\mathcal G}(\pi^n))},
\end{align}
where $\tilde{\mathcal{G}}$ is the normalized EFE by reducing the maximum EFE in all policy. The evaluation of EFE for each rollout is computed by looking up the EFE grid map. We use MPPI-Generic~\cite{vlahov2024mppi} to parallelize the rollout evaluations on a GPU.

\section{Experiments}
To demonstrate the robustness of the proposed framework to state and observation uncertainty, we conducted navigation experiments without an initial pose in real-world and simulation environments. We evaluated the proposed framework using a desktop PC equipped with a 12th Gen Intel(R) Core(TM) i9-12900K CPU and NVIDIA GeForce RTX 4090 GPU.
\begin{figure}[t]
  \centering
   \vspace{0.5em}
  \begin{tabular}{cc}
    \includegraphics[height=0.19\textheight]{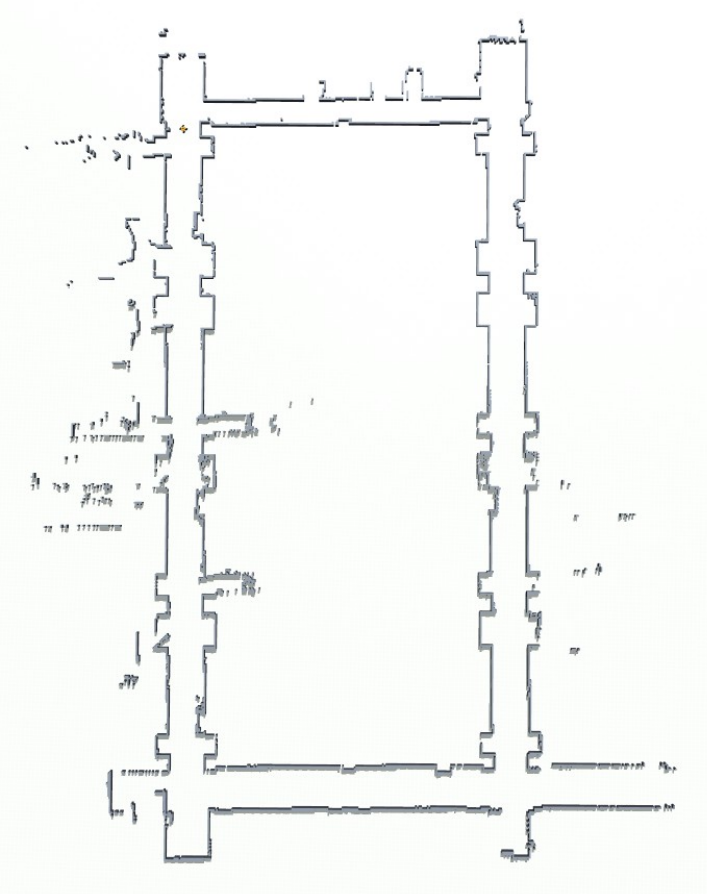}&
    \includegraphics[height=0.19\textheight]{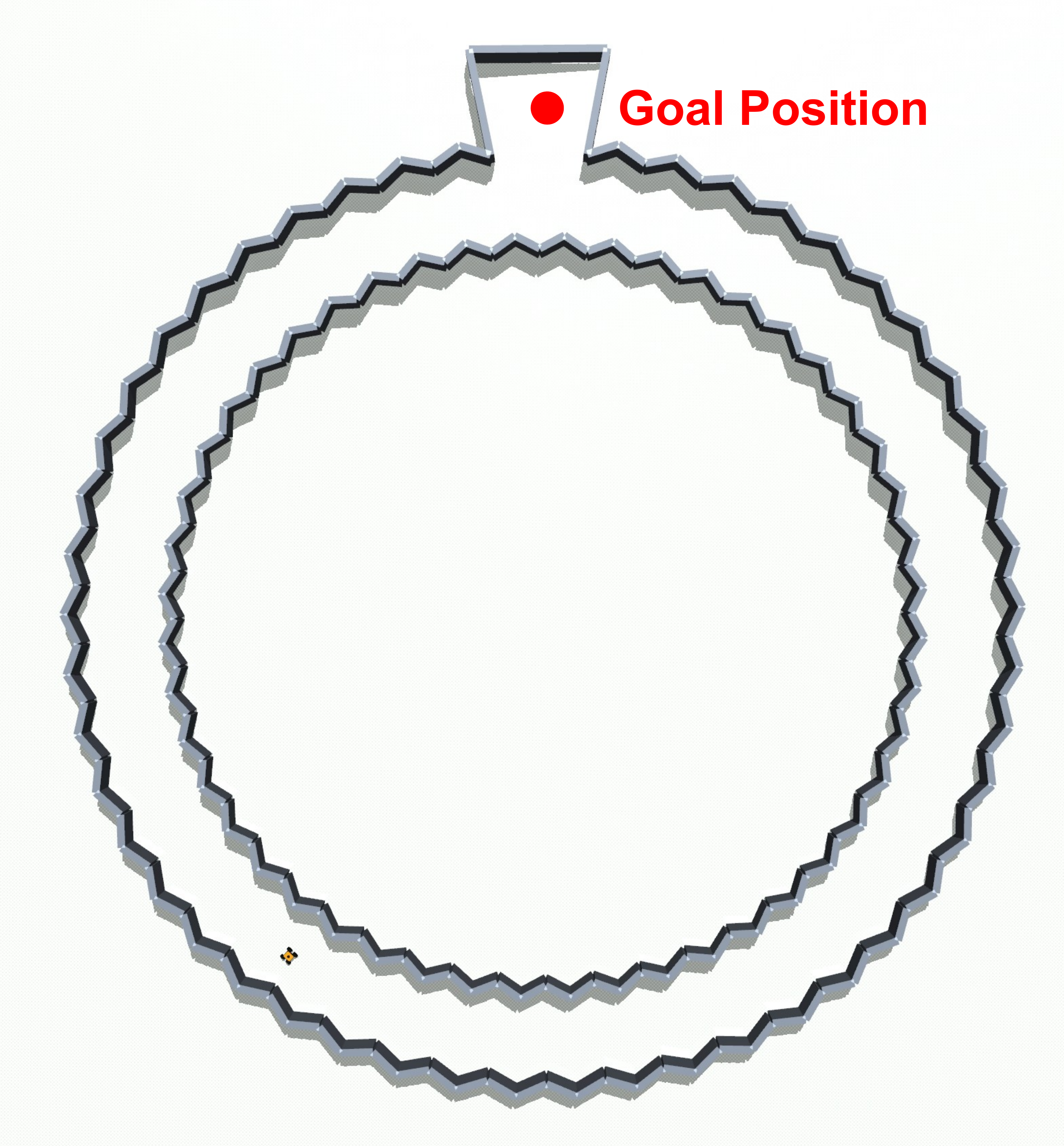}\\
    \normalfont\footnotesize (a) Corridor & \normalfont\footnotesize (b) Synthetic
  \end{tabular}
   \caption{Simulation environments. (a) Environment reproducing the real-world experimental setup where the goal is randomly generated in the corridor. (b) Environment designed to simulate extreme state ambiguity caused by perceptual aliasing where the goal is fixed at the red point.}
  \label{fig:environment}
\end{figure}
\begin{figure}[t]
   \centering
   \vspace{0.5em}
   \includegraphics[width=\linewidth]{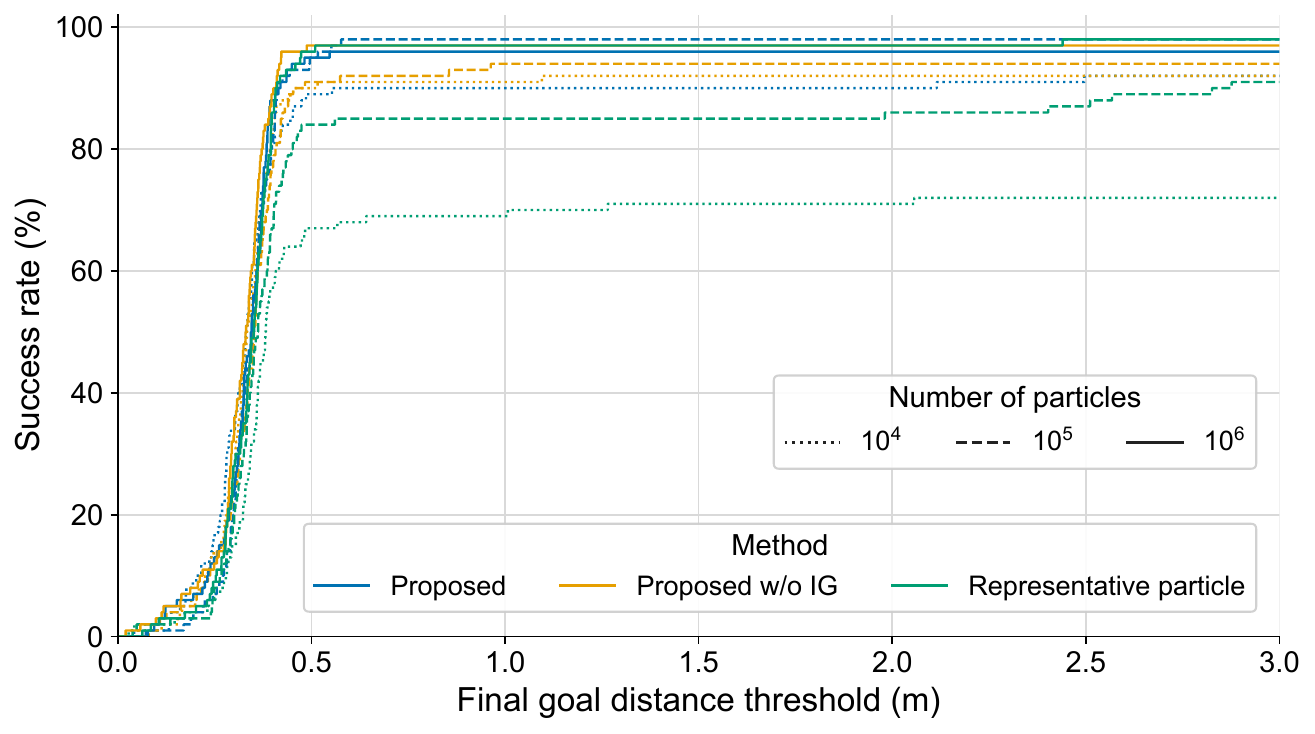}
   \captionof{figure}{Success rates for different numbers of particles in the corridor environment.}
   \label{fig:sr_corridor_particles}
   \vspace{0.5em}

   \includegraphics[width=\linewidth]{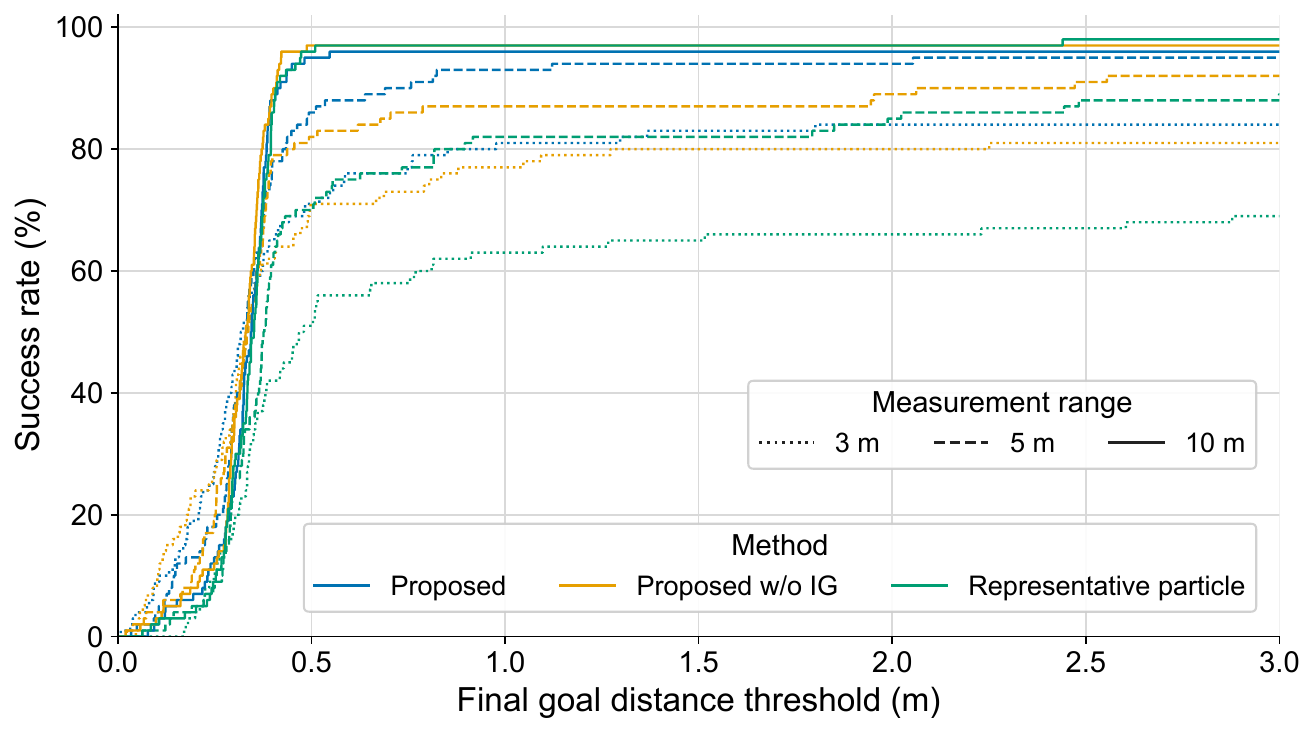}
   \captionof{figure}{Success rates for different maximum measurement ranges in the corridor environment.}
   \label{fig:sr_corridor_range}
   \vspace{0.5em}

   \includegraphics[width=\linewidth]{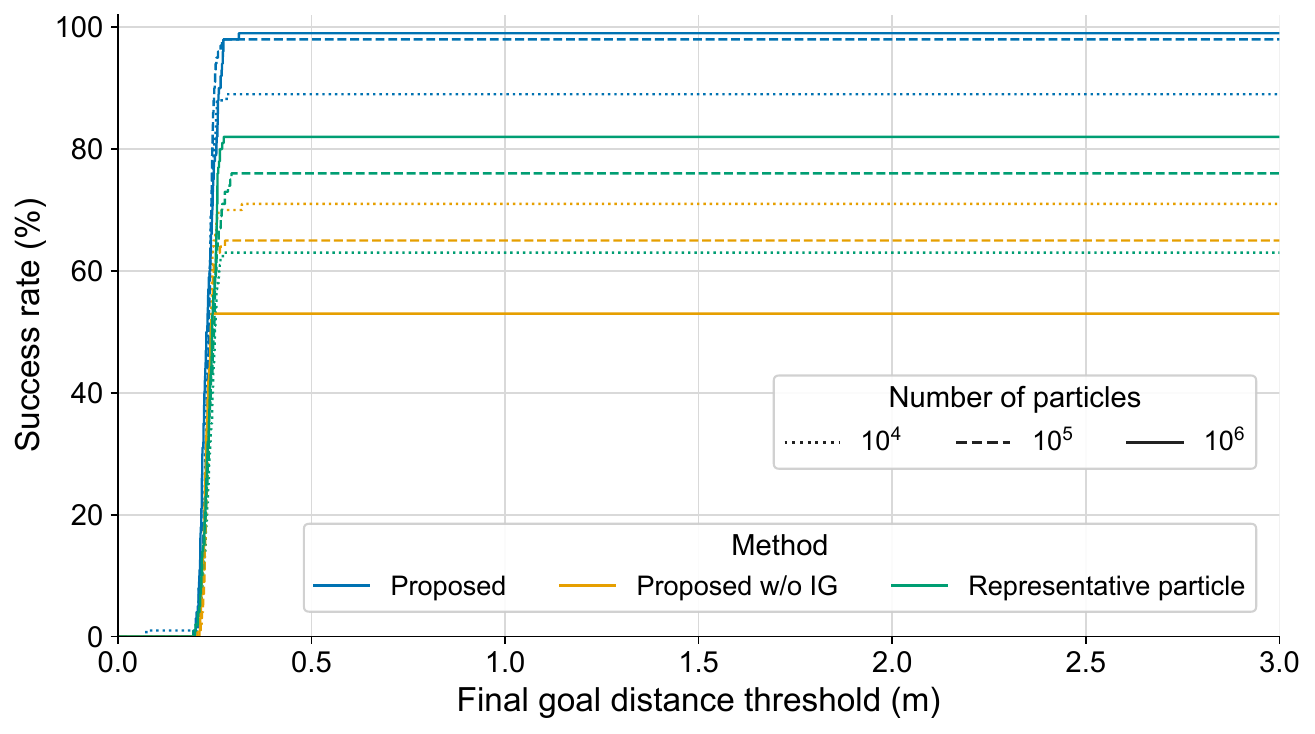}
   \captionof{figure}{Success rates for different numbers of particles in the synthetic environment.}
   \label{fig:sr_synthetic}
\end{figure}

\subsection{Experimental Setup in Simulation}
We conducted the experiments in two simulation environments using MuJoCo~\cite{todorov2012mujoco}, shown in Fig.~\ref{fig:environment}: the corridor environment and the synthetic environment. The corridor environment reproduces the real-world experimental environment and was used to quantitatively evaluate the proposed framework. The synthetic environment was designed to evaluate navigation performance under extreme state uncertainty. This environment consists of a circular corridor with a radius of 12 [m] and a single recessed room that serves as the goal. Because the corridor contains repetitive and symmetric structures, the robot must deal with persistent ambiguity in its pose estimate to successfully reach the goal. In contrast, once the robot observes the room, the state uncertainty is substantially reduced.

We also evaluated two variants of the proposed framework for comparison. First, we evaluated the proposed framework without the information gain term to investigate the effectiveness of planning that actively induces information gathering behaviors under high state uncertainty. Second, we evaluated a variant using the representative particle extraction as the conventional navigation stack, in which planning and control module is performed separately from the localization module, and only a single representative pose estimate is used. This comparison was designed to demonstrate the need to directly incorporate the complex posterior distribution into planning and control. 

In addition, we evaluated each method under different parameter settings for the number of particles (i.e., $10^4$, $10^5$, and $10^6$) to investigate robustness to different levels of state uncertainty. We also evaluated each method by changing the maximum measurement range of the range sensor (i.e., 3, 5, and 10 [m]). For each setting, only points within the maximum measurement range were used, allowing us to investigate the robustness of each method as the state uncertainty increased.

Each method terminates navigation when either the current goal cost falls below a threshold of 0.5 [m] or the simulation time reaches a predefined limit. For each trial, we set the simulation time limit to 10 times the time required for navigation using the ground-truth robot pose to reach the goal. Note that the variant using the representative particle extraction used the current goal cost of the representative particle pose for termination.
\begin{table}[t]
    \centering
   \vspace{0.5em}
    \caption{AUC (\%) for each experimental condition.}
    \label{tab:auc}

    \begin{tabular}{cccc}
        \toprule
        Condition & Proposed & Proposed w/o IG & RP \\
        \midrule

        \multicolumn{4}{@{}l}{\textit{~~~Corridor environment: number of particles}} \\
        \cmidrule(l){1-4}
        $10^6$ & 85.5 & \textbf{86.8} & 86.4 \\
        $10^5$ & \textbf{86.8} & 83.2 & 76.2 \\
        $10^4$ & 81.0 & \textbf{81.9} & 62.6 \\

        \midrule
        \multicolumn{4}{@{}l}{\textit{~~~Corridor environment: measurement range}} \\
        \cmidrule(l){1-4}
        $10\,\mathrm{m}$ & 85.5 & \textbf{86.8} & 86.4 \\
        $5\,\mathrm{m}$ & \textbf{83.7} & 79.1 & 73.4 \\
        $3\,\mathrm{m}$ & \textbf{74.1} & 71.3 & 57.0 \\

        \midrule
        \multicolumn{4}{@{}l}{\textit{~~~Synthetic environment: number of particles}} \\
        \cmidrule(l){1-4}
        $10^6$ & \textbf{91.3} & 49.0 & 75.5 \\
        $10^5$ & \textbf{90.4} & 59.9 & 69.9 \\
        $10^4$ & \textbf{82.2} & 65.5 & 58.0 \\

        \bottomrule
    \end{tabular}
\end{table}
\begin{figure}[t]
   \centering
   \includegraphics[width=1.0\linewidth]{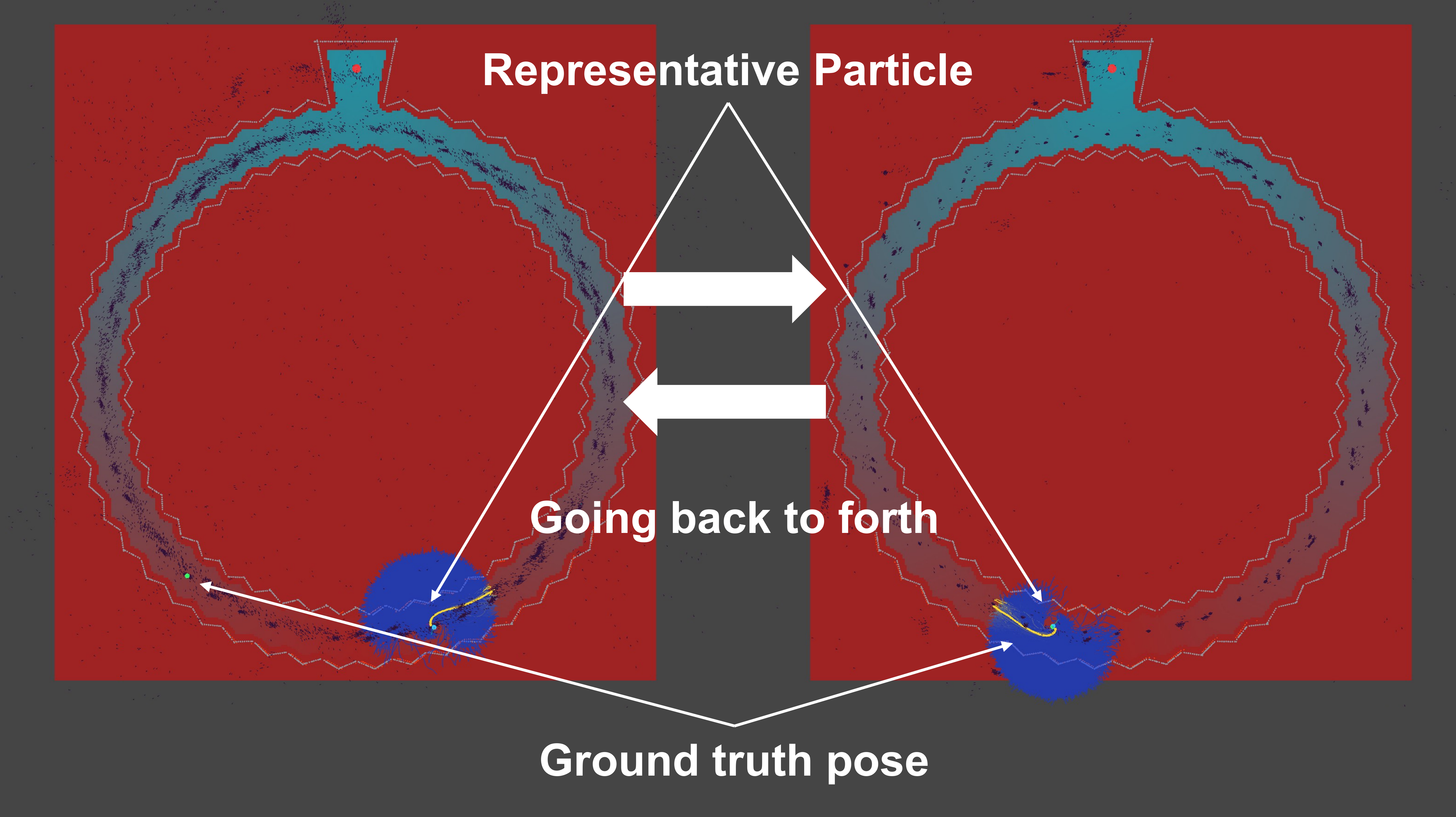}
   \caption{Navigation in the synthetic environment for the variant using the representative particle as the conventional navigation stack. The cost map shows the cost-to-go map. Because the representative particle is extracted unreliably due to the perceptual aliasing, this method often fails to reach the goal.}
\label{fig:representative_particle}
\end{figure}

We evaluated the success rate for each setting over 100 trials. In the corridor environment, each trial was generated by randomly sampling an initial robot pose and a goal position separated by at least 10 [m]. In the synthetic environment, a fixed goal position located within the room was used for all trials. A trial was considered successful if the distance between the goal and the final ground-truth robot position was below a specified threshold. We report the success rate for each setting while varying this success threshold.

\subsection{Experimental Result in Simulation}
\subsubsection{In Corridor Environment}
Fig.~\ref{fig:sr_corridor_particles} shows the success rate in the corridor for different numbers of particles, while fixing the maximum measurement range at 10 [m]. Conversely, Fig.~\ref{fig:sr_corridor_range} shows the success rate when the maximum measurement range was varied while the number of particles was fixed at $10^6$. Table~\ref{tab:auc} shows the area under the curve (AUC) for each of the results presented in Fig.~\ref{fig:sr_corridor_particles}, Fig.~\ref{fig:sr_corridor_range}, and Fig.~\ref{fig:sr_synthetic}. The proposed framework demonstrated high robustness to changes in both parameters. 

The variant using the representative particle extraction often failed to complete navigation because, under high state ambiguity, an incorrectly extracted representative particle could cause the robot to falsely determine that it had reached the goal and terminate navigation prematurely. The variant without the information gain term also sometimes failed because the robot became stuck until the trial timeout. This occurred when the planning and control module converged to a locally optimal policy under high state ambiguity. In contrast, the proposed framework actively generated information gathering behaviors to resolve the state ambiguity in such situations, thereby achieving a higher success rate.
\begin{figure*}[t]
   \centering
   \vspace{0.5em}
   \includegraphics[width=1.0\linewidth]{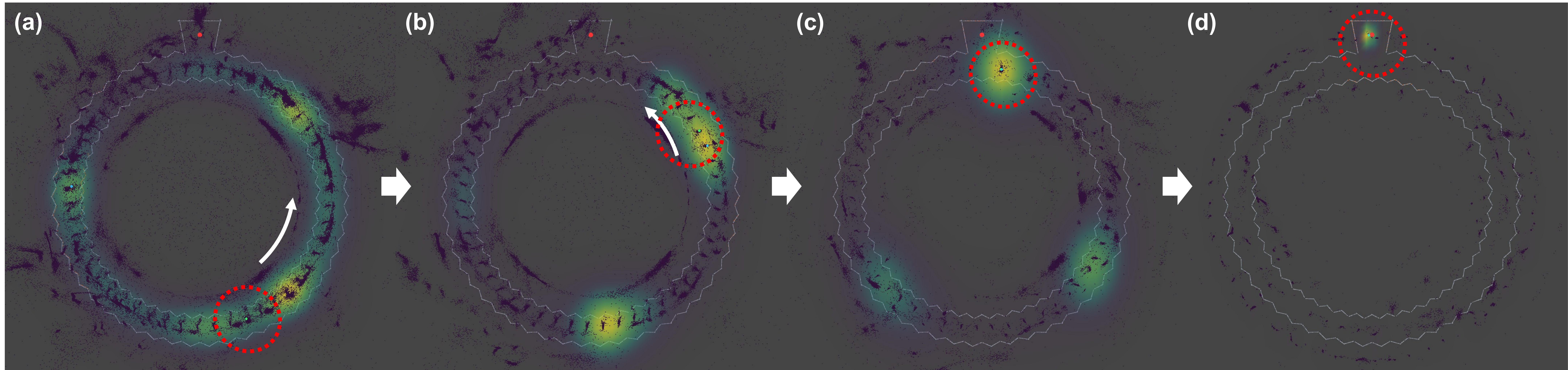}
   \caption{The evolution of the particle distribution of the robot pose together with the probability density estimated using kernel density estimation. (a) The initial posterior is highly uncertain and contains multiple modes distributed around the perceptually aliased circular corridor. (b) As the robot moves, an incorrect mode is rejected because the room predicted under that hypothesis is not observed. (c) Observing the distinctive geometry of the room increases the probability mass around the correct pose and suppresses the remaining false modes. (d) The posterior becomes unimodal around the ground-truth pose as the robot reaches the goal.}
\label{fig:proposed_synthetic}
\end{figure*}

\subsubsection{In Synthetic Environment}
Fig.~\ref{fig:sr_synthetic} shows the success rate in the synthetic environment for different numbers of particles, fixing the maximum measurement range at 10 [m]. Unlike the results in the corridor environment, the proposed framework without the information gain exhibited the lowest success rate. The robot frequently stopped because perceptual aliasing caused the costs associated with different actions to become nearly identical. Notably, the success rate decreased as the number of particles increased. This result suggests that, as the approximated posterior distribution of the state became more accurate, the cost landscape under perceptual aliasing became increasingly uniform, making the robot stop. The variant using the representative particle could partially resolve state ambiguity by moving toward a low cost direction determined from the pose of the representative particle. However, because this decision was based on a single representative hypothesis, the robot often moved back and forth between competing hypotheses and eventually reached the trial timeout, as shown in Fig.~\ref{fig:representative_particle}. 
\begin{figure}[t]
   \centering
   \includegraphics[width=1.0\linewidth]{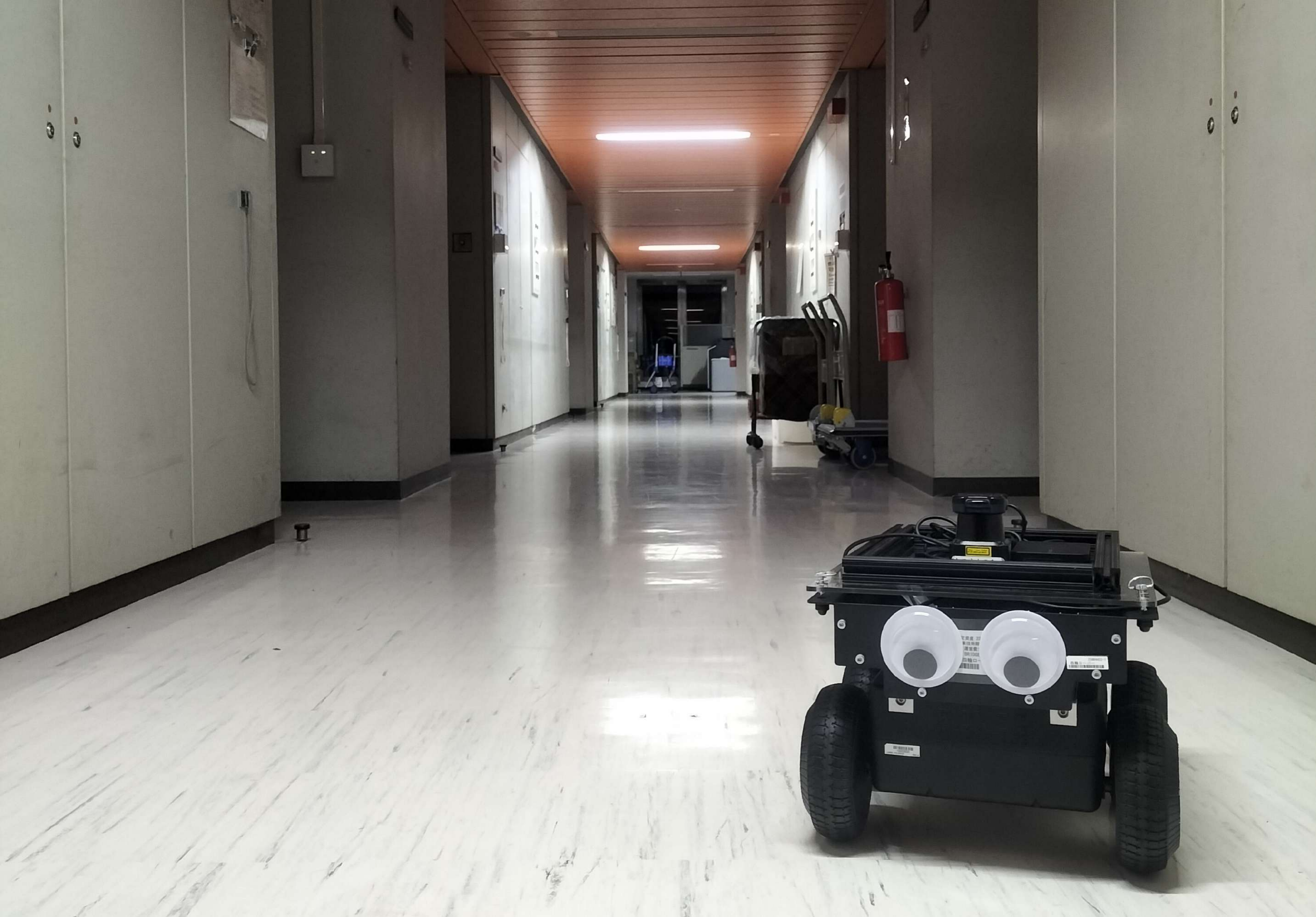}
   \caption{Real-world environment and robot used in the experiments. Because the environment contains the structures that cause perceptual aliasing, the state uncertainty is high. In additional, to make the experiments more challenging, we did not provide the proposed framework with the initial robot pose.}
\label{fig:robot}
\end{figure}

In contrast, the proposed framework achieved a high success rate because it accounted for state ambiguity during planning and selected information gathering actions that reduced uncertainty before proceeding toward the goal. Fig.~\ref{fig:proposed_synthetic} shows the evolution of the particle distribution together with the probability density estimated using kernel density estimation. At the beginning of navigation, the posterior was highly uncertain and multimodal, as shown in Fig.~\ref{fig:proposed_synthetic}a. In Fig.~\ref{fig:proposed_synthetic}b, the upper-right mode observed disappeared because the robot failed to observe a point cloud corresponding to the room, even though the particles associated with that hypothesis moved to positions in front of the room. Once the robot began observing point clouds of the room, the probability mass concentrated around the correct pose, while that associated with the other modes suppressed, as shown in Fig.~\ref{fig:proposed_synthetic}c. Eventually, the proposed framework estimated a posterior distribution containing only the mode around the correct pose, as shown in Fig.~\ref{fig:proposed_synthetic}d.

\subsection{Real-world Experiment}
To further demonstrate the robustness and practical applicability of the proposed framework, we conducted experiments in a real-world environment. Fig.~\ref{fig:environment}a and Fig.~\ref{fig:robot} show the experimental environment, including regions where perceptual aliasing occurs. We used the Rover Mini from Rover Robotics, a skid-sterr mobile robot, and mounted a HOKUYO UTM-30LX-EW on the robot. We set the number of particles to $10^6$ and the maximum measurement range to 10 [m].

Over 10 trials, the proposed framework successfully reached the goal in all trials. The average computation time per timestep was 30 [ms], including 18 [ms] for the localization module and 12 [ms] for the planning and control module. These computation times were sufficiently below the perception and planning interval 100 [ms] demonstrating that the entire framework can operate in real-time on a single GPU. For details of this experiment, readers are refered to the supplementary video.

\section{Conclusion}
This work presented a novel navigation framework that integrates active inference with large-scale sampling-based probabilistic inference for range-based robot navigation on a prior map. The proposed framework was evaluated in both real-world and simulated environments with an unknown initial pose and demonstrated robust navigation under high state uncertainty. These results suggest that tightly integrating state estimation, planning and control within a unified probabilistic framework is a promising alternative to conventional navigation stacks.

The proposed framework also has potential to serve as a basis for a more general unified framework for robot motion planning. One current limitation is the Gaussian action distribution assumed by MPPI. Extending the framework to higher dimensional state and action spaces will require handling greater ambiguity of the state and representing nonlinear and multimodal action distributions. Another important direction is to enable the robot to maintain and exploit such action distributions over longer time horizons, allowing it to select actions that simultaneously pursue the task goal and resolve ambiguity through planning. Addressing these challenges could enable the robot to perform more adaptive and intelligent decision-making under uncertainty.

Furthermore, the experimental results showed that the conventional navigation stack did not always reach the goal under high state uncertainty, whereas the proposed framework demonstrated robust navigation by accounting for state uncertainty through the EFE computed from over a nonparametric posterior distribution of the state. This result suggests that the EFE may also provide a useful objective for learning-based decision-making. An interesting direction for future work is therefore to investigate reinforcement learning approaches in which neural networks are trained using objectives derived from the EFE, potentially enabling more intelligent and uncertainty-aware robot behavior.


\addtolength{\textheight}{-12cm}   






\bibliographystyle{IEEEtran}
\bibliography{reference}

\end{document}